\documentclass[11pt]{article}

\usepackage[preprint]{acl}

\usepackage{times}
\usepackage{latexsym}

\usepackage[T1]{fontenc}
\usepackage[utf8]{inputenc}

\usepackage{microtype}

\usepackage{inconsolata}

\usepackage{graphicx}

\title{ Higher-Order Symbolic Guidance for Faithful LLM Reasoning: A Neuro-Symbolic Approach to Team-Level Behavioral Prediction }

\author{Nisrine Ait Khayi\\
  Accenture\\
  \texttt{nisrine.ait.khayi@accenture.com}}

\begin{document}
\maketitle
\begin{abstract}
The main research question of this work is: Within a structured organizational change benchmark (EChO), to what extent can category-level  rules discovered through higher-order induction systematically guide a state-aligned neural executor to achieve faithful, interpretable team-level behavioral predictions, and what is the associated trade-off between rule-adherence and unconstrained model performance? To address this question, we introduce 15 learned category-level rules as inspectable hypothesis space distilled from a 200-instance EChO benchmark, coupled with HumanLM — chosen specifically to ground qualitative emotional and behavioral evidence without the semantic drift of standard auto-regressive LLMs. The framework evaluates team responses across five psychologically grounded dimensions: emotional stage, energy, attitude, EVLN response, and resistance type. Experimental results demonstrate high rule-adherence faithfulness, reaching 97.9\%, while characterizing a quantified rule-adherence-performance trade-off. These findings demonstrate that higher-order symbolic constraints enable explainable behavioral prediction across multidimensional psychological constructs, establishing a quantifiable benchmark for neuro-symbolic execution faithfulness.
\end{abstract}

\section{Introduction}

Interpreting aggregate team dynamics during organizational transitions is challenging due to the multidimensional nature of behavioral responses to disruption. Raw qualitative narratives (e.g. survey comments, status reports) are difficult to model because teams exhibit complex mixtures of resistance and engagement.
The symbolic-to-LLM paradigm is defined as a system where symbolic logic acts as a boundary at each structural layer of the LLM. An important symbolic integration occurs at the context-level, where symbolic rules are dynamically injected into the LLM’s prompt window to bound and structure knowledge before inference. Neuro-symbolic methods are crucial for organizational domains where black box predictions lack verifiable causal rationales.
In existing research, auto-regressive rule execution using Natural Language (NL) or First-Order Logic (FOL) frequently exhibits low faithfulness\citep{pan2023logic,lyu2023faithful,kim2026formalization}.  This degradation stems from two primary bottlenecks : (1) First Order-Logic (FOL) rigidity:  FOL quantifies over strictly over domain  objects, limiting its capacity for  predicate abstraction needed to capture behavioral dynamics across different textual scenarios, and (2) auto-regressive execution drift:  standard LLMs optimize for surface-level token continuation rather than physiological coherence; they frequently misinterpret emotional and behavioral qualitative text, hallucinate antecedents, and generate unfaithful justification that contradicts the logical rules they were instructed to follow.
To address these limitations, we propose a neuro-symbolic approach that achieves faithful, interpretable team-level behavioral predictions. Reasoning is governed by category-level rules discovered via higher-order induction; learned from data \citep{glanois2022neuro}, yielding 15 inspectable clauses distilled from a 200-instance EChO benchmark. The symbolic rules are executed by a state-aligned HumanLM \citep{wu2026humanlm}, which mitigates the semantic drift of standard auto-regressive LLMs during qualitative evidence grounding. The proposed framework produces team-level predictions across five behavioral dimensions: emotional stage, energy, attitude, EVLN response, and resistance type. 
Our main contributions are: 
\begin{enumerate}
    \item \textbf{A structured Neuro-Symbolic Benchmark:} we introduce a 200-instance organizational change benchmark grounded in the Employee Change Orientation (EChO) framework, designed specifically for neuro-symbolic execution faithfulness.
    \item \textbf{State-Aligned Symbolic Guidance:} we propose a neuro-symbolic approach that pairs 15  category-level rules induced through Higher-Order Induction  with a state-aligned executor (HumanLM) that mitigates semantic drift while adhering to an inspectable symbolic hypothesis space.
    \item \textbf{Empirical Faithfulness and Trade-off Characterization:} we empirically demonstrate a rule-adherence faithfulness (97.9\%) across five grounded psychological dimensions, and a quantified trade-off between symbolic rule-adherence and unconstrained model performance.
\end{enumerate}
\section{Related Work}
Recent research has increasingly integrated neuro-symbolic reasoning at the context-level. For example, Logic-of-Thought (LoT) prompting applies propositional logic to extract and expand intermediate constraints within the prompt window\citep{liu2025logic}.  Extending beyond propositional representations, frameworks such as Symbolic Chain-of-Thoughts (SymbCoT) \citep{xu2024faithful} and related LLM-driven reasoning pipelines \citep{li2024leveraging} translate natural language context into symbolic expressions (e.g., FOL rules), construct step-by-step deductive plans, and verify reasoning chains against potential contradictions.  
However prior research identifies challenges of auto-regressive rule execution ; using Natural Language or Firs-Order-Logic; in maintaining faithfulness\citep{pan2023logic,lyu2023faithful,kim2026formalization}.  This degradation stems from four primary factors:
\begin{enumerate}
\item Optimization for next-token ‘s probability rather than global logical consistency, which induces execution drift along reasoning trajectories;
\item Belief bias when in-context symbolic constraints conflict with pretrained model knowledge;
\item Variable-binding errors during multi-step reasoning; and 
\item Unconstrained generation, where free-form token sampling introduces predictive variance. 
\end{enumerate}
This work extends existing research by investigating the faithfulness of neural execution of symbolic rules. Specifically, we examine whether EChO-grounded category-level rules induced through Higher-Order Rule Induction (HRI) systematically guide a state-aligned neural executor (HumanLM) in predicting multidimensional emotional and behavioral responses to organizational change.   
\section {Problem Definition and Benchmark Construction}
\subsection{EChO-Organizational Change Prediction Task}
We formulate team behavioral prediction task as a neuro-symbolic structured prediction problem. The model predicts - for qualitative and survey-based team observations collected during organizational transitions- aggregate outcomes across five psychologically grounded dimensions: Kübler-Ross emotional stage (denial, anger, bargaining, depression, acceptance) \citep{joseph2025kubler}, energy (high, low), attitude (positive, negative), EVLN behavioral response (exit, voice, loyalty, neglect) \citep{grima2012}, and resistance type (cognitive: “I don’t get it”, emotional: “I don’t like it”, rational: “It won’t work”).
The inference has three sequential stages: 
\begin{enumerate}
\item \textbf{Change Component Inference:} Extracting change component from unstructured team profiles;
\item \textbf{Context Enrichment and Category-Level Rule Selection:} Unifying change component with attribution locus to select the matching rule for each team instance;
\item \textbf{Rule-Guided Neural Execution:} Using a state-aligned neural executor (HumanLM) to evaluate qualitative evidence against symbolic antecedents and predict joint behavioral outcome.
\end{enumerate}
\paragraph{Change Component Inference:}
The change component is inferred using an LLM:
\begin{equation}
c_i = f_{\mathrm{LLM}}(d_i)
\end{equation}
where $c_i$ is the inferred change component for the
team instance $d_i$. The inferred components across
the full dataset are:
\begin{equation}
C = \{c_i\}_{i=1}^{N}.
\end{equation}
\paragraph{EChO Enrichment and Category-Level Rule Selection:}
The original team instance, together with the annotated
EChO locus (e.g., internal team locus versus external
leadership locus), is enriched into a structured
composite profile $x_i$ with the inferred change
component:
\begin{equation}
x_i = (d_i, c_i, l_i),
\end{equation}
where $l_i$ denotes the annotated EChO attribution
locus. The full enriched dataset is represented as:
\begin{equation}
\mathcal{D} = \{x_i\}_{i=1}^{N}.
\end{equation}
Let $\mathcal{H} = \{r_1, r_2, \ldots, r_m\}$ denote
the inspectable hypothesis space of $m=15$
 category-level rules induced through higher-order induction.
For each enriched team instance $x_i$, the model
selects the candidate rule $r_i^* \in \mathcal{H}$
that best matches the contextual attributes of
the team:
\begin{equation}
r_i^* =\mathrm{arg\,max}_{r \in \mathcal{H}}
\mathrm{Match}(r, x_i).
\end{equation}
\paragraph{Rule-Guided Emotional and Behavioral Prediction:}
The selected symbolic rule $r_i^*$ provides the
primary symbolic guidance for predicting the
joint behavioral outcome vector:
$y_i \in \mathcal{Y}$:

\begin{equation}
y_i = (y_i^{\mathrm{stage}},
        y_i^{\mathrm{energy}},
        y_i^{\mathrm{attitude}},\\
       y_i^{\mathrm{EVLN}},
        y_i^{\mathrm{resist}}).
\end{equation}

Here, $y_i^{\mathrm{stage}}$ denotes the emotional
stage, $y_i^{\mathrm{energy}}$ the energy level,
$y_i^{\mathrm{attitude}}$ the attitude,
$y_i^{\mathrm{EVLN}}$ the EVLN behavioral response,
and $y_i^{\mathrm{resist}}$ the resistance type.

The state-aligned neural executor HumanLM \citep{wu2026humanlm}, parses the qualitative
free-text evidence in $d_i$ to verify whether
the contextual narrative satisfies the symbolic
preconditions of rule $r_i^*$.

Conditioned on this verification, the executor
generates the final joint prediction:

\begin{equation}
\hat{y}_i =
f_{\mathrm{HumanLM}}(x_i, r_i^*).
\end{equation}

This formulation makes the prediction $\hat{y}_i$
auditable and traceable to the selected symbolic
rule $r_i^*$ and grounded in the textual evidence.

\subsection{EChO-Grounded Synthetic Benchmark Construction}
We evaluate our proposed approach on the EChO benchmark; a synthetic evaluation suite comprising 200 instances grounded in the   Employee Change Orientation (EChO) meta-framework \citep{brazzale2026employee}. Instances were synthesized to:
\begin{enumerate}
\item Instantiate the causal structure (change type -> attribution locus -> emotional/behavioral responses);
\item Mirror the structural characteristics of organizational change assessment dataset (the target real-world dataset for future validation);
\item Operationalize the five-core EChO behavioral patterns encoded within our category-level rules induced via higher-order induction; and 
\item Introduce demographic and organizational variance through simulated teams spanning different international regions, change scenarios, change interventions, qualitative behavioral evidence in the natural-language cues, and affective profiles. 
\end{enumerate}

During data synthesis, we enforced self-correction verification across five criteria: (1) logical alignment between quantitative scores and qualitative responses, (2) region variance, (3) balance instance distributions across change types; (4) theoretical grounding in EChO taxonomy; and (5) variance across affective distributions. Furthermore, we incorporated self-debiasing to remove Western-centric baseline biases, specifically towards external circumstances as the default explanation and voice-like behavior as the primary response across for all change types. 
Because 200-instance benchmark was expanded from 5 verified enterprise seeds,  and grounded in EChO taxonomy -- from which our 15 HOIC rules have been distilled -- it establishes a theoretical  construct validity for controlled evaluation of rule-execution faithfulness, while external validity on real organizational dataset is left for the future.

\section {Neuro-Symbolic Approach}
\subsection {Framework Overview} 
\begin{figure}[t]
  \includegraphics[width=\columnwidth]{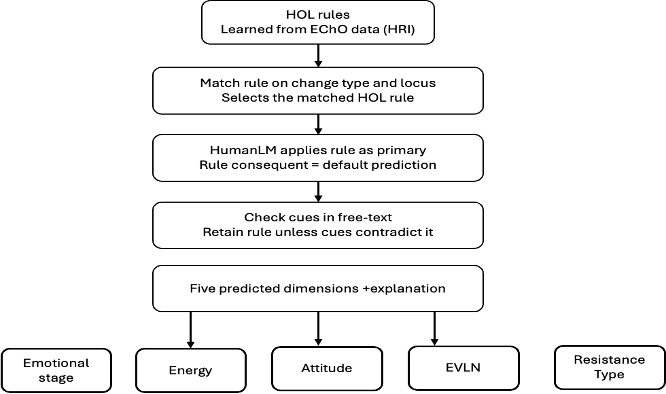}
  \caption{Proposed neuro-symbolic framework
    for organizational change response prediction.}
  \label{fig:neuro_symbolic_approach}
\end{figure}

Our proposed neuro-symbolic approach (Figure~\ref{fig:neuro_symbolic_approach}) learns the category-level rules induced via higher-order induction from data,  and HumanLM executes them to predict five psychologically grounded dimensions with explicit explanations.
\subsection{Hierarchical Rule Induction Algorithm}
Building on \citet{glanois2022neuro}, we learn categorical-level  rules through an EChO-grounded adaptation/extension of Hierarchical Rule Induction. Our model introduces four extensions to the HRI algorithm: (1) EChO-grounded proto-rules (2) semantic soft-unification mechanism that align qualitative natural-language evidence with symbolic change predicates, (3) EChO-constrained differentiable path selection, and (4) joint behavioral induction.

\paragraph{EChO-Grounded Higher-Order Proto-Rules:}
 Our proposed model is instantiated through EChO-grounded higher-order proto-rules. The proto-rule structure is:
\begin{equation}
\begin{array}{l}
\forall P, x:\; \big( P(x) \wedge \mathit{Locus}(P, L_P) \\
\quad \wedge\, \mathit{Polarity}(P, S_P) \big)
\rightarrow \mathit{Response}(x, \rho_P)
\end{array}
\label{eq:proto-rule}
\end{equation}
where $P \in \mathcal{P}$ ranges over organizational-change predicates such as
$\mathit{MacroChange}(\cdot)$, $\mathit{NegativeDigitalChange}(\cdot)$, and
$\mathit{ControlReductionChange}(\cdot)$; $L_P$ and $S_P$ are the attribution
locus and polarity assigned to $P$ by the EChO matrix; and
$\rho_P \in E \times G \times A \times V \times R$ is the response tuple learned by HRI.

The proto-rule is higher-order because $P$ ranges over organizational-change predicates rather than over individual team instances alone. The EChO matrix grounds this higher-order schema by instantiating $P$ and assigning its locus
$L_P$ and polarity $S_P$ (e.g., $\mathit{MacroChange}$, external, negative).
These grounded antecedents define the hypothesis space for HRI, while the corresponding emotional and behavioral consequents are learned from data. For each of the five grounded antecedents, we retain the three consequent tuples with the highest association weight, yielding 15 category-level rules of the form:
\begin{equation}
(\mathit{category}, \mathit{locus}, \mathit{polarity})
\rightarrow (E, G, A, V, R)
\label{eq:learned-rule}
\end{equation}
where $E$ denotes emotional stage, $G$ energy, $A$ attitude, $V$ the EVLN
behavioral response, and $R$ resistance type. For example:
\begin{equation}
\begin{array}{l}
(\mathit{MacroChange}, \mathit{external}, \mathit{negative}) \rightarrow \\
\quad (\mathit{anger}, \mathit{low}, \mathit{negative}, \mathit{neglect}, \mathit{rational})
\end{array}
\label{eq:rule-example}
\end{equation}

\begin{table}[t]
\centering
\small
\begin{tabular}{lll}
\hline
\textbf{Change category ($P$)} & \textbf{Locus ($L_P$)} & \textbf{Polarity ($S_P$)} \\
\hline
MacroChange            & external       & negative \\
MicroPositiveChange    & external       & positive \\
NegativeDigitalChange  & circumstantial & negative \\
PositiveDigitalChange  & internal       & positive \\
ControlReductionChange & external       & negative \\
\hline
\end{tabular}
\caption{EChO-grounded instantiations of the proto-rule (Eq.~\ref{eq:proto-rule}),
defining the antecedent hypothesis space for HRI.}
\label{tab:echo-groundings}
\end{table}

Table~\ref{tab:echo-groundings} presents the EChO patterns used as proto rules to constrain the antecedent hypothesis space for hierarchical rule induction.  The main EChO-change categories considered are: (1) macro-changes, affecting populations of employees  such as downsizing, job insecurity, privatization,  and broader organizational change, restructuring), (2) micro-changes, involving  localized improvements to job characteristics or working conditions, such as work design), (3) negative digital changes including job threatening automation, role-displacing AI,  (4) positive digital changes, including IT system implementation and digital workflow automation,  and (5) control-reduction changes, including   intensified workloads and reduced job resources.
\paragraph{Semantic-Soft-Unification:}
Our EChO-grounded Hierarchical Rule Induction model performs semantic
soft-unification between qualitative natural-language representations of
free-text comments---capturing behavioral and attribution cues---and EChO
symbolic change predicates. The qualitative text is represented using a
1536-dimensional embedding:
\begin{equation}
x_{\mathit{text}} \in \mathbf{R}^{1536}
\end{equation}
The text representation is then projected into the symbolic HRI space and
normalized:
\begin{equation}
h_{\mathit{text}} = \mathrm{normalize}\left( W x_{\mathit{text}} \right)
\end{equation}
where $W$ is a learnable projection matrix. For each candidate EChO change
category predicate $c_i$, with learned symbolic embedding $h_{c_i}$, and the
text representation, the semantic soft-unification is computed as:
\begin{equation}
\sigma_i = \exp\!\left( -\gamma \, \| h_{\mathit{text}} - h_{\mathit{category}} \|_2^2 \right)
\end{equation}
where $\gamma$ controls the sensitivity of the unification score to the Squared
Euclidean distance between the qualitative text representation and the
symbolic category representation. The resulting coefficient $\sigma_i$
provides a differentiable measure of the degree to which the qualitative
evidence semantically unifies with the symbolic candidate change predicate $c_i$.
\paragraph{EChO Constrained Differentiable Path Selection:}
Following semantic soft-unification, the model constrains candidate rule
pathways using the EChO attribution locus associated with each proto-rule.
First, the locus acts as a hard structural constraint. For rule $i$,
\begin{equation}
g_i \in \{0, 1\}
\end{equation}
indicates whether the rule locus matches the annotated EChO locus. We then
construct a masked unified score:
\begin{equation}
\tilde{\sigma}_i = \left\{
\begin{array}{ll}
\sigma_i, & g_i = 1 \\
-\infty,  & g_i = 0
\end{array}
\right.
\end{equation}
Then the final path weight is:
\begin{equation}
w_i = \mathrm{softmax}(\tilde{\sigma})_i
\end{equation}

\paragraph{Joint Behavioral Induction.}
The selected EChO pathways are mapped to emotional and behavioral consequents
through a learnable association weight matrix linking $P$ candidate EChO paths
to the joint response space:
\begin{equation}
W_{\mathit{assoc}} \in \mathbf{R}^{P \times 320}
\end{equation}
where $P = 5$ in the current model and
$320 = 5_E \times 2_G \times 2_A \times 4_V \times 4_R$.

A semantic mask is applied to the association matrix to remove behavioral
consequents that are inconsistent with the polarity encoded by the
corresponding EChO proto-rule:
\begin{equation}
\tilde{W}_{p,y} = \left\{
\begin{array}{ll}
W_{p,y}, & M_{p,y} = 1 \\
-\infty, & M_{p,y} = 0
\end{array}
\right.
\end{equation}
where $M$ denotes the semantic compatibility mask. The constrained association
logits are then normalized across the 320 possible consequents:
\begin{equation}
A_{p,y} = \mathrm{softmax}\left( \tilde{W}_{p,:} \right)_y
\end{equation}
A joint probability distribution over the 320 possible emotional and behavioral
response configurations is computed as a product between the normalized EChO
path weights obtained from the path selection stage and these path-specific
association probabilities:
\begin{equation}
P(y \mid x) = \sum_{p=1}^{P} w_p(x) \, A_{p,y}
\end{equation}
The learned associations can be decoded into interpretable symbolic rules.
For example:
\begin{equation}
\begin{array}{l}
\mathit{MacroChange} \wedge \mathit{external} \rightarrow \\
\quad (\mathit{anger}, \mathit{low}, \mathit{negative}, \mathit{neglect}, \mathit{rational})
\end{array}
\end{equation}
\subsection{LLM Integration}
HumanLM \citep{wu2026humanlm} executes the matched category-level rules when they are consistent with the emotional and behavioral cues in the qualitative free text.
The reasoning follows these steps:(1) Identify the category-level rule that matches the annotated EChO change category and locus, (2) Apply the consequent of the matched category-level rule as the primary prediction, (3)Check whether each predicted emotional and behavioral outcome is supported or contradicted by the qualitative text, (4) Retain the rule-based outcome unless clear textual evidence contradicts it, and (5) Provide an explanation of why the matched  category-level rule produces the predicted emotional and behavioral targets.
This structured reasoning enables HumanLM to predict a comprehensive multi-dimensional behavioral profile of each team, combining emotional and behavioral predictions.

\subsection{Training and Optimization}
The model is optimized using a composite objective consisting of four loss terms: (1) joint loss, (2) marginal loss, (3) path loss, and (4) rule-association loss. Additional details on the training procedure and
optimization objectives are provided in
Appendix~\ref{app:training_optimization}.
\section{Experiments}
We conducted a series of experiments to address these research questions : 
\begin{enumerate}
\item Can learned category-level rules  through higher-order induction guide a state-aligned neural executor (HumanLM) to achieve faithful, interpretable team-level behavioral predictions?
\item What predictive cost does rule-adherence incur relative to unconstrained model performance?
\end{enumerate}
\subsection{Implementation Details }
For category-level rule training, qualitative team comments were represented using 1536-dimensional text embeddings and projected into 9-dimensional HRI latent symbolic space. Semantic soft unification used an exponential sensitivity factor of gamma=0.5. The HRI model was trained with a batch size of 1 -- to support iterative exploration and optimization of the combinatorial rule space -- for 1000 epochs -- as extended optimization to allow repeated refinement of candidate rule combinations through semantic unification -- and optimized with Adam with a learning rate of 1e-4 and a weight decay of 1e-4. A scheduler was used with mode = “min”, factor = 0.5, patience = 20, threshold = 1e-4, and minimum learning rate = 1e-6. For reproducibility, as a PyTorch random seed was fixed to 61. 
Rather than training an inductive classifier, the HRI algorithm performs symbolic knowledge distillation: it compresses the 200 instances into 15 category-level rules that capture the 5 general EChO patterns while stripping away all instance-level text and neural parameters. Consequently, HumanLM (and baseline executors) must still perform genuine zero-shot reasoning  over each instance's raw qualitative text to disambiguate among candidate rules and detect cue-driven exceptions. To verify that this distillation does not overfit, we compared the Top-3 rules per antecedent induced on a stratified 160/20/20 train/validation/test split against those induced on the full 200-instance-benchmark. Both settings recover the highly similar 15-rule hypothesis space $\mathcal{H}$ (15/15 rule-set overlap), up to minor rank swaps between the 2nd and 3rd sibling rules and vocabulary label alignment between \texttt{none} and \texttt{unspecified}. Because the distilled symbolic hypothesis space $\mathcal{H}$  across 160 split and full 200-instance corpus, we evaluate zero-shot neural execution (HumanLM, GPT-5,Gemini) across all full 200 instances. For Multi-LLM-As-Judge annotation, three LLMs were used. GPT-5 was used with low reasoning effort and max-output-tokens = 8000, Claude Sonnet 4.5 was used with max-token=32000, and Gemini 2.5 Pro was used as the third evaluator. For category-rule-guided emotional and behavioral prediction, HumanLM was used with a model” snap-stanford/humanlm-opinion” and max-tokens = 4000. HumanLM was provided with the teams’ qualitative texts and a complete set of learned rules.
\subsection{Results}
\subsubsection{Construct-Valid Performance}
The proposed neuro-symbolic approach -- Higher-Order Induced Category-level
rules (HOIC) + HumanLM -- and four baselines are evaluated across five EChO
dimensions using balanced accuracy and F1 score (reported as balanced
accuracy/F1; Table~\ref{tab:performance}).

\paragraph{Emotional stage.}
HOIC+HumanLM achieves near-ceiling performance (0.993/0.986), matching
HOIC+GPT-5, HOIC+Gemini, and CoT+HumanLM. Across the three HOIC-based
conditions, the executors select a rule from the matched antecedent group in
all 200 decisions, with the selected rule's consequent matching the gold label
in 198 cases. Predictions on this dimension are therefore both accurate and
correctly attributed to the learned HOIC rules. CoT+HumanLM matches this
accuracy without rules, indicating that on emotional stage the HOIC rule set
contributes attribution rather than predictive power.

\paragraph{Energy and attitude.}
All conditions reach 1.00 on energy and attitude, which are near-deterministic
given the bounded change-profile variance and change-scenario variety of the
synthetic benchmark.

\paragraph{EVLN.}
EVLN is solid for HOIC+HumanLM (0.789/0.813), well above HOIC+GPT-5
(0.497/0.489) and HOIC+Gemini (0.494/0.487). HumanLM  departs on 9 of 200 EVLN decisions to recover exit and loyalty, which are absent from the learned rule consequents. CoT+HumanLM is higher still (0.940/0.938); the
rule-free ablation reaches the same macro-F1 (0.940), indicating that this
advantage derives from the absence of a rule anchoring the prediction to
neglect rather than from the reasoning steps.

\paragraph{Resistance type.}
Resistance type is the weakest dimension throughout. HOIC+HumanLM
(0.772/0.570) exceeds HOIC+GPT-5 (0.660/0.536) and HOIC+Gemini (0.664/0.539).
The \textit{unspecified (insufficient textual evidence in judge annotation)} label, which occurs in 50 of the 200 teams, is absent
from the learned rule consequents. HumanLM predicts it 14 times, matching gold
in each case, while the general-purpose executors assign \textit{none (active absence of resistance in rule consequent)} instead
(41 and 45 times), a label that occurs in the rules' consequents. CoT+HumanLM
achieves higher performance (0.916/0.743), correctly recovering
\textit{unspecified} in 36 of 50 instances. The two rule-free conditions -- HumanLM-only and CoT+HumanLM -- differ on resistance type (0.64 vs.\ 0.74 F1), suggesting that chain-of-thought reasoning contributes mainly to resistance-type prediction.

\begin{table*}[t]
\centering
\small
\begin{tabular}{lccccc}
\hline
\textbf{Approach} & \textbf{Emotional stage} & \textbf{Energy} & \textbf{Attitude} & \textbf{EVLN} & \textbf{Resistance type} \\
\hline
HOIC+HumanLM & 0.993/0.986 & 1.000/1.000 & 1.000/1.000 & 0.789/0.813 & 0.772/0.570 \\
CoT+HumanLM  & 0.993/0.986 & 1.000/1.000 & 1.000/1.000 & 0.940/0.938 & 0.916/0.743 \\
HOIC+GPT-5   & 0.993/0.986 & 1.000/1.000 & 1.000/1.000 & 0.497/0.489 & 0.660/0.536 \\
HOIC+Gemini  & 0.993/0.986 & 1.000/1.000 & 1.000/1.000 & 0.494/0.487 & 0.664/0.539 \\
HumanLM-only & 0.990/0.990 & 1.000/1.000 & 1.000/1.000 & 0.910/0.940 & 0.830/0.640 \\
\hline
\end{tabular}
\caption{Construct-valid performance per emotional and behavioral dimension
(balanced accuracy/F1; in-sample, $n = 200$).}
\label{tab:performance}
\end{table*}
\subsubsection{Faithfulness}
\paragraph{Rule-adherence faithfulness.}
To evaluate whether HumanLM's predictions remain consistent with the HOIC rules,
we measure, for each dimension, whether the predicted value falls within the set
of values permitted by the HOIC rules matched on the change type:
\begin{equation}
\begin{array}{l}
\mathrm{Faithfulness} = \\[2pt]
\quad \displaystyle
\frac{\mbox{\# predictions in rule-permitted set}}
     {\mbox{\# predictions}}
\end{array}
\end{equation}
Departures (out-of-set predictions) are analyzed separately as cue-driven
overrides.

\begin{table}[t]
\centering
\small
\begin{tabular}{lccc}
\hline
\textbf{Head} & \textbf{In-set} & \textbf{Total} & \textbf{Faithfulness} \\
\hline
Emotional stage & 200 & 200  & 100.0\% \\
Energy          & 200 & 200  & 100.0\% \\
Attitude        & 200 & 200  & 100.0\% \\
EVLN response   & 194 & 200  & 97.0\% \\
Resistance type & 185 & 200  & 92.5\% \\
\hline
Total           & 979 & 1000 & 97.9\% \\
\hline
\end{tabular}
\caption{Rule-adherence faithfulness per dimension
($n = 200$ instances $\times$ 5 heads $= 1000$ head-decisions; in-sample).}
\label{tab:faithfulness}
\end{table}

HumanLM's predictions are rule-consistent in 97.9\% of head-decisions
(979/1000).Per head, faithfulness ranges from 100\% (emotional stage,
energy, attitude) to 92.5\% (resistance type). The prompt specifies  a rule-primary execution
constraint: apply the matched
rule; retain it unless clearly contradicted by the emotional and behavioral
cues in the text. The 21 out-of-set decisions comprise six departures on EVLN decisions,supported by textual cues contradicting
the learned rule consequents (Table~\ref{tab:evln_overrides}
in Appendix~\ref{app:rule_adherence_faithfulness}), and 15 resistance-type departures reflecting 
rule-vocabulary gap.
Rule adherence (97.9\%) and the accuracy cost of the rules
(Table~\ref{tab:performance}) do not present a contradiction: set membership
measures whether a prediction is rule-permitted, not whether it is correct.

\subsubsection{Text-Compatible Counterfactual Test}
In the text-compatible counterfactual test, after perturbing resistance type from rational to cognitive, while holding the remaining response dimensions fixed, and perturbations semantically compatible with the qualitative evidence, HumanLM followed the counterfactual consequent in 16 of 21 valid macro change instances (76.2\%). On the five non-compliant cases,  HumanLM selected an alternative symbolic rule in four instances, and selected the counterfactual rule but overrode its perturbed consequent in one instance. 
These results demonstrate  non-strict symbolic execution. Instead, it exhibits high rule-following fidelity while retaining context-sensitive reasoning during rule selection and consequent execution.
\begin{table}[t]
\centering
\small
\begin{tabular}{lcc}
\hline
\textbf{Metric} & \textbf{Resistance type} \\
\hline
Valid macro\_changes instances        & 21  \\
Counterfactual consequent compliance  & 16/21 (76.2\%)  \\
Counterfactual rule selected          & 17/21 (81.0\%) \\
Unperturbed consequent stability      & 83/84 (98.8\%)\\
\hline
\end{tabular}
\caption{Text-compatible counterfactual faithfulness test.}
\label{tab:counterfactual}
\end{table}

\subsubsection{Error Analysis}
Of the 1000 head-level decisions, 50 differ from the gold label (emotional
stage 2, EVLN 6, resistance type 42). In all 50, HumanLM applied the rule's
value. The errors fall into three types:
\begin{enumerate}
  \item \textbf{Vocabulary gap.} In 36 cases, the gold resistance type is
        \textit{unspecified}, a value absent from the rule vocabulary;
        HumanLM followed the rule.
  \item \textbf{Missed override.} In six cases, the gold label lies outside the
        permitted set of the matched group (five \textit{exit} for EVLN,
        instances 7, 29, 105, 109, 144; one \textit{cognitive} for resistance
        type, instance 140). The text contains cues contradicting the rule value
        (e.g., ``quietly updating resumes'', ``seeking transfer''), but HumanLM
        retained the rule value in all six cases, treating the contradictions as
        insufficient to override it.
  \item \textbf{Rule-selection error.} In eight cases, HumanLM applied a rule
        from the correct group whose value on one head differs from the gold
        label, while a sibling rule carries the gold value (emotional stage: 19, 105;
        EVLN: 191; resistance type: 21, 36, 91, 95, 117). In all eight, judge
        agreement is below 3/3, and HumanLM's value matches at least one judge's
        label: on the 2/3-agreement instances it matches the minority judge, and
        on the 1/3-agreement instances the gold label is not a reliable target.
        Within-group selection errors are therefore concentrated on ambiguous
        annotations.
\end{enumerate}

\begin{table}[t]
\centering
\small
\begin{tabular}{lccc}
\hline
\textbf{Head} & \textbf{3/3} & \textbf{2/3} & \textbf{1/3} \\
\hline
Emotional stage & 0/168 & 2/32  & -- \\
EVLN            & 0/150 & 5/49  & 1/1 \\
Resistance type & 24/125 & 13/63 & 5/12 \\
\hline
\end{tabular}
\caption{HumanLM errors by judge agreement (errors/instances).}
\label{tab:errors-agreement}
\end{table}

Table~\ref{tab:errors-agreement} shows that HumanLM's predictions on unanimous
labels are error-free for emotional stage and EVLN (0/168 and 0/150); all
errors on these heads occur where the judges disagreed. The 24 resistance-type
errors on unanimous labels (24/125) are entirely due to the
\textit{unspecified} vocabulary gap.
\section{Discussion}
\paragraph{Faithfulness.}Within the EChO benchmark, induced higher-order rules effectively guide HumanLM’s predictions. The neural executor’s outputs remain within the rule-permitted consequent set in 97.9\% of decision and follow perturbed rule consequents in counterfactual tests (76.2\% for resistance type). Departures from the rules are text-grounded: HumanLM recovers exit and loyalty on EVLN, which GPT-5 and Gemini do not achieve under the same rules.  However, the counterfactual cases in  which HumanLM does not adopt the perturbed consequent indicate that rule execution is not strictly enforced.
\paragraph{Bounded Cost.}Rule adherence incurs an accuracy cost relative to  rule-free execution only on  two dimensions: (1) EVLN ( 0.13 F1), where the cost stems from rule coverage (exit and loyalty appear in no learned rule),  and (2) resistance type ( 0.07 F1) , where it stems mainly from the absence of \textit{unspecified} from rule vocabulary. 
\paragraph{}Having established construct validity on the EChO benchmark, interpretable behavioral and emotional predictions are powerful tools for change management leadership. By leveraging a neuro-symbolic framework, the HOIC-rules model: (1) flags resisting teams while explaining the logical chain behind their resistance, pinpointing actionable root causes, (2) shifts the organizational strategy to proactive interventions, and (3) establishes a risk-level ranking of teams to optimize resource allocation (e.g. coaching, training).
\section{Conclusion}
We introduce a neuro-symbolic approach combining EChO-grounded higher-order-induced category-level
rules (HOIC) with a state-aligned executor (HumanLM) for team-level behavioral prediction of responses to organizational change. The experimental results demonstrate high rule-adherence faithfulness (97.9\%) across the five dimensions and 76.2\% compliance with counterfactual rule
perturbations for resistance type. These findings
demonstrate substantial but non-strict symbolic
execution, with a bounded predictive accuracy cost
relative to rule-free inference.
\section{Limitations and Future Work}
Our evaluation has several limitations. The first limitation is that the approach reaches 1.0 in the balanced accuracy and F1-score for the energy and attitude. This deterministic evaluation is attributed to the bounded change profile variance (2.0) and change scenario variety (2.0). This can be checked with real organizational change data in the next step. The resistance type limitation traces to the vocabulary gap in the HRI rule-learning algorithm: its value vocabulary for resistance type (cognitive, emotional, rational, none) omits the unspecified category used in annotation (present in 50 instances, predominant in the non-resisting positive change teams), substituting none. Consequently, the degradation of resistance type performance (rules-on 0.77 vs. rules-off 0.83).  Aligning the rule-learning and prediction vocabularies with the annotation schema (adding unspecified) could address this limitation.

\section*{Acknowledgments}
We thank Cheng, Winnie for helpful discussions and feedback, the Talent \& Organization Intelligence \& Insights (I\&I) Global Lead team for providing access to the real seed instances, the Agentic AI Center of Excellence for providing access to the large language models used in this work, and Talent team for sponsoring this research.
\bibliography{custom}

\appendix

\section{EChO Synthetic Benchmark Evaluation}
\label{app:annotation_evaluation}
\begin{table}[t]
\centering
\small
\setlength{\tabcolsep}{3pt}
\begin{tabular}{cccc}
\hline
\shortstack{\textbf{Logical}\\\textbf{alignment}} &
\shortstack{\textbf{Change profile}\\\textbf{variance}} &
\shortstack{\textbf{Change scenario}\\\textbf{variety}} &
\shortstack{\textbf{EChO}\\\textbf{grounding}} \\
\hline
4.0/5.0 & 2.0/5.0 & 2.0/5.0 & 4.0/5.0 \\
\hline
\end{tabular}
\caption{EChO-synthetic benchmark evaluations.}
\label{tab:bench_evaluation}
\end{table}
We evaluate EChO benchmark across four dimensions (Table1). The dataset demonstrates strong internal coherence and construct validity, scoring 4.0/5.0 on logical alignment and EChO grounding.  Scores for change profile variance (2.0/5.0) and scenario variety (2.0/5.0) are lower reflecting the bounded diversity expected when expanding 5 real instances from organizational change assessment dataset. This constrained parametrization was chosen intentionally to isolate neuro-symbolic fidelity from environmental noise.
Ground-truth behavioral dimensions were annotated using a multi-LLM-as-judge. To ensure a rigorous annotation reasoning, the consensus protocol was operationalized via Sternberg’s theory of insight, comprising three sequential phases:
\begin{itemize}
    \item \textbf{Selective Encoding:} extracting psychologically relevant affective signals
    \item \textbf{Selective Comparison:}comparing emotional cues against the Kübler-Ross model, energy markers against ECM (Energy-commitment Model), cognitive stances against ABC model (Affective- Behavioral-Cognitive; Eagly et al.,1998), and behavioral signals against EVLN model (Grima et al.,2012); and 
    \item \textbf{Selective Combination:}integrating comparative findings to establish ground-truth labels across Kübler-Ross emotional stage, energy, attitude, EVLN response, and resistance type.  
\end{itemize}

\section{Training and Optimization}
\label{app:training_optimization}
The model is optimized using a composite objective consisting of four loss terms:
\begin{equation}
\mathcal{L}_{\mathit{total}} = \mathcal{L}_{\mathit{joint}} + \mathcal{L}_{\mathit{rule}}
+ 0.5 \times \mathcal{L}_{\mathit{path}} + 0.1 \times \mathcal{L}_{\mathit{marginal}}
\end{equation}

\paragraph{Joint loss.}
The joint loss supervises the final joint distribution over all 320 response
combinations:
\begin{equation}
\mathcal{L}_{\mathit{joint}} = -\log P_{\theta}\left( E^{*}, G^{*}, A^{*}, V^{*}, R^{*} \mid x, l \right)
\end{equation}
where $x$ is the qualitative team representation and $l$ is the EChO locus.

\paragraph{Marginal loss.}
The marginal loss directly supervises each prediction dimension separately:
\begin{equation}
\mathcal{L}_{\mathit{marginal}} = -\sum_{d \in \{E, G, A, V, R\}} \log P\left( y_d^{*} \mid x, l \right)
\end{equation}
where $d$ indexes the five dimensions (emotional stage $E$, energy $G$,
attitude $A$, EVLN response $V$, and resistance type $R$), $y_d^{*}$ is the
ground-truth label for dimension $d$, and $P(y_d^{*} \mid x, l)$ is the
probability the model assigns to the correct label for that dimension.

\paragraph{Path loss.}
The path loss penalizes the model when the ground-truth EChO path $C^{*}$
receives low probability, encouraging the locus-constrained soft-unification
mechanism to assign the highest normalized path weight to the correct EChO
pathway:
\begin{equation}
\mathcal{L}_{\mathit{path}} = -\log \frac{\exp\left( \tilde{\sigma}_{C^{*}} \right)}
{\sum_{j=1}^{P} \exp\left( \tilde{\sigma}_{j} \right)}
\end{equation}
where $P$ is the number of candidate EChO paths, $\tilde{\sigma}_j$ is the
locus-masked soft-unification score for path $j$, and the denominator sums over
all admissible candidate paths.

\paragraph{Rule-association loss.}
The rule-association loss encourages the learned association matrix to assign
high probability to the correct joint emotional and behavioral consequent for
the ground-truth EChO pathway:
\begin{equation}
\mathcal{L}_{\mathit{rule}} = -\log \frac{\exp\left( \tilde{W}_{C^{*}, j^{*}} \right)}
{\sum_{k=1}^{320} \exp\left( \tilde{W}_{C^{*}, k} \right)}
\end{equation}
where $C^{*}$ is the ground-truth EChO path, $j^{*}$ is the ground-truth joint
emotional and behavioral target, and $\tilde{W}_{C^{*}, k}$ is the semantically
constrained association score between path $C^{*}$ and joint response $k$.

\section{Distilled Category-Level Rules (HOIC)}
\label{app:hoic_rules}

The complete hypothesis space
$\mathcal{H} = \{r_1,\ldots,r_{15}\}$
comprises 15 category-level rules distilled
through Higher-Order Rule Induction (HRI)
from the 200-instance EChO benchmark.

Each rule maps a change category and attribution
locus to a joint emotional and behavioral
consequent $(E,G,A,V,R)$, representing emotional
stage, energy, attitude, EVLN response, and
resistance type, respectively. The three
highest-ranked consequent tuples are retained
for each change category.

\paragraph{Macro Changes (external).}
\begin{flushleft}
\small
$r_1$: anger, low, negative, neglect, rational\\
$r_2$: depression, low, negative, neglect, emotional\\
$r_3$: depression, low, negative, neglect, rational
\end{flushleft}

\paragraph{Micro Positive Change (external).}
\begin{flushleft}
\small
$r_4$: acceptance, high, positive, voice, none\\
$r_5$: acceptance, high, positive, voice, rational\\
$r_6$: acceptance, high, positive, voice, cognitive
\end{flushleft}

\paragraph{Negative Digital Change (circumstantial).}
\begin{flushleft}
\small
$r_7$: anger, low, negative, neglect, emotional\\
$r_8$: anger, low, negative, neglect, rational\\
$r_9$: depression, low, negative, neglect, emotional
\end{flushleft}

\paragraph{Positive Digital Change (internal).}
\begin{flushleft}
\small
$r_{10}$: acceptance, high, positive, voice, rational\\
$r_{11}$: acceptance, high, positive, voice, cognitive\\
$r_{12}$: acceptance, high, positive, voice, none
\end{flushleft}

\paragraph{Control Reduction Change (external).}
\begin{flushleft}
\small
$r_{13}$: anger, low, negative, neglect, rational\\
$r_{14}$: depression, low, negative, neglect, rational\\
$r_{15}$: anger, low, negative, voice, rational
\end{flushleft}

\section{Rule-Adherence Faithfulness}
\label{app:rule_adherence_faithfulness}
Examples of text-grounded EVLN departures
are provided in
Table~\ref{tab:evln_overrides}.
\begin{table}[t]
\centering
\scriptsize
\setlength{\tabcolsep}{2pt}
\renewcommand{\arraystretch}{1.15}

\begin{tabular}{@{}llll@{}}
\hline
\textbf{Instance} &
\textbf{Rule} &
\textbf{Textual Cue} &
\textbf{Output} \\
\hline
132 (macro) &
neglect &
Updating resume &
exit \\

52,65,115,146 &
neglect &
Resisting, proposing &
voice \\

4 (pos. digital) &
voice &
Not speaking loudly &
loyalty \\
\hline
\end{tabular}

\caption{Examples of text-grounded EVLN
departures from HOIC rule consequents.
In each case, the textual cue supports
the output and contradicts the rule.}
\label{tab:evln_overrides}
\end{table}

\end{document}